\documentclass[conference]{IEEEtran}
\usepackage[T1]{fontenc}
\usepackage{cite}
\usepackage{amsmath,amssymb}
\usepackage{booktabs}
\usepackage{url}
\usepackage{tikz}
\usepackage{makecell}
\usetikzlibrary{arrows.meta}

\definecolor{nSand}{HTML}{EFE6D2}
\definecolor{nSlate}{HTML}{D9E2E8}
\definecolor{nSlateD}{HTML}{BFCFDA}
\definecolor{nClay}{HTML}{F0D9C6}
\definecolor{nSage}{HTML}{D8E3CF}
\definecolor{nSageD}{HTML}{BCD2AE}
\definecolor{nStone}{HTML}{ECEAE5}
\definecolor{nSlateLine}{HTML}{5F7F96}
\definecolor{nClayLine}{HTML}{B27A55}
\definecolor{nSageLine}{HTML}{6E8F5F}
\definecolor{nSlateBg}{HTML}{F1F4F6}
\definecolor{nClayBg}{HTML}{FAF2EB}
\definecolor{nSageBg}{HTML}{F2F6EE}
\definecolor{nInk}{HTML}{3A3F44}

\title{Removing Shortcuts Is Not Enough: Auditing Graph Reasoning}

\author{
\IEEEauthorblockN{Farizeh Aldabbas\IEEEauthorrefmark{1}\IEEEauthorrefmark{2}\IEEEauthorrefmark{3},
Hossam Elsafty\IEEEauthorrefmark{1}\IEEEauthorrefmark{2}\IEEEauthorrefmark{3},
Rafet Sifa\IEEEauthorrefmark{1}\IEEEauthorrefmark{2}\IEEEauthorrefmark{3}}
\IEEEauthorblockA{
\IEEEauthorrefmark{1}University of Bonn, Bonn, Germany\\
\IEEEauthorrefmark{2}Lamarr Institute, Bonn, Germany\\
\IEEEauthorrefmark{3}Fraunhofer IAIS, Sankt Augustin, Germany}
}

\begin{document}
\maketitle

\begin{abstract}
Reasoning benchmark accuracy can overstate intended ability when simpler rules
recover the labels. We audit synthetic Controlled Chain-Following (CCF) tasks
for task validity, held-out acquisition, and controlled extrapolation, and
separately test label sufficiency on an exploratory slice of a published graph
benchmark. In original CCF, the target is the only entity occurring once; a
parameter-free counting rule reaches 100\% without following edges, and
distractor probes that break this cue drop checkpoint accuracy to
21--50\%. A controlled two-hop task that rules out count-only solutions is
acquired in all five seeds by both learned-absolute and rotary encodings.
On a larger task, auxiliary edge supervision raises acquisition passes
from 2/5 to 5/5 (learned) and 4/5 to 5/5 (RoPE), yet accuracy still falls
from near 100\% at query distance 2 to 24--32\% at distances 3--4 with
graph size and positions fixed; a post-hoc reuse of the matched-ablation
checkpoints finds no reliable extrapolation benefit from the auxiliary
loss there, and
doubling encoder depth helps learned positions but hurts RoPE sharply. On
the connected NLGraph
cycle-detection slice, node and edge counts recover all 191 test labels -- a
valid algorithm, not an annotation artifact -- and a four-fold token-budget
increase removes most LLM output truncation but still leaves step-by-step
accuracy near the constant-answer baseline. The same two LLMs also show
strong prompt sensitivity on CCF (82--96\% step-by-step vs.\ 1--25\% direct at
distance 4). These findings underscore the need to distinguish task
validity, acquisition, extrapolation, and evaluation protocol when
interpreting benchmark scores.
\end{abstract}


\section{Introduction}

Benchmark scores are often used to decide whether a model can be trusted to
reason. That trust is justified only if the benchmark requires the intended
reasoning: a benchmark that a simpler rule can solve overstates what a high
score means. The risk is acute for graph reasoning, where Transformers and
large language models (LLMs) are evaluated on edge lists and path queries
\cite{wang2023nlgraph,fatemi2024talk}, whose structural regularities --
node frequencies, degrees, token positions -- can reveal the answer without
traversing the graph. Prior work documents systematic failures of
compositional generalization and the role of architectural bias
\cite{lake2018generalization,dziri2023faith,csordas2021devil,
ontanon2022making,hupkes2020compositionality}, and positional encodings are
known to affect length extrapolation \cite{press2022train,anil2022exploring,
kazemnejad2023impact,ruoss2023randomized}. A controlled benchmark can isolate
such effects only if its labels require the intended computation and the
compared models receive comparable training exposure.

We apply established task validity, acquisition, and extrapolation checks to the
CCF case study, then separately test label sufficiency on the independently
published NLGraph cycle task. The main case study uses a shuffled list of
directed edges forming a chain $e_0\!\to e_1\!\to\cdots\to e_d$, followed by
the start entity $e_0$; the model must output the final entity $e_d$ (the
\emph{sink}), and the chain depth $d$ sets the difficulty. The original task
is a synthetic chain-following benchmark that we ourselves constructed in
earlier unpublished work to compare positional encodings and analyze
Effective Attention Reach (EAR); we audit our own prior construction here,
rather than an externally designed benchmark.\footnote{%
This paper audits one synthetic task suite of our own prior design (CCF, with
three variants) and one externally published task (the NLGraph cycle-detection
slice, Section~\ref{sec:nlgraph-results}); it is not a survey of many external
graph-reasoning benchmarks.} We call the original task and its controlled
variants the \emph{Controlled Chain-Following} (CCF) task suite, audited
with three checks, each of which can fail independently:
\begin{itemize}
\item \emph{Task validity.} Does a cheaper rule make chain following
unnecessary?
\item \emph{Held-out acquisition.} Do models reach high accuracy on new
examples from the same distribution, across several random seeds?
\item \emph{Controlled extrapolation.} When only the \emph{query distance}
(the number of edges from the queried entity to the sink) increases and
everything else is fixed, does accuracy hold?
\end{itemize}
A positive answer to one check is no evidence for the others. We also use the
same controlled task families to test how two pretrained LLMs respond to
prompting, and we test whether part of the earlier positional-encoding gap
reflects the training layout.

\subsection{Contributions}

\begin{itemize}
\item \textbf{Counting exposes a shortcut in CCF and a valid invariant in
NLGraph.} Singleton counting solves the original benchmark at every depth;
distractor edges lower checkpoint accuracy to 21--50\%. NLGraph's connected
cycle-detection graphs let node/edge counts recover all 191 test labels
without traversal.
\item \textbf{Local supervision improves acquisition but not, by itself,
extrapolation.} A two-hop task is learned by both encodings in all five
seeds once count-only solutions are ruled out. On a larger task, a matched
20-run ablation raises acquisition passes from 2/5$\to$5/5 (learned) and
4/5$\to$5/5 (RoPE), but a post-hoc reuse of those checkpoints on their
pre-specified deeper test shows no consistent distance-3/4 benefit among
pairs that acquire the task (3 of 6 up, 3 down).
\item \textbf{Acquisition does not ensure extrapolation, and more depth is
not a fix.} With graph size and positions fixed, locally supervised models
trained on distances 1--2 fall to 24--32\% at distances 3--4. Doubling
encoder depth (4$\to$8 layers, same gate) helps learned positions modestly
(to 33.4\%) but hurts RoPE sharply (to 11.5\%, one seed below 1\%) --
not a simple capacity shortfall.
\item \textbf{LLM scores depend on how the model is prompted (exploratory).}
Qwen2.5-7B and Gemma-3-4B reach 82--96\% at query distance 4 writing out
their steps, but 1--25\% answering directly, under two naming schemes;
their direct-answer accuracy on the original task falls with depth, unlike
the exact counting rule.
\end{itemize}
\section{Related Work}
\label{sec:related}

\subsection{Compositional generalization and task validity}

Compositional generalization asks whether a model can recombine familiar
parts in structurally novel ways, made concrete by SCAN-style evaluations
and later taxonomies
\cite{lake2018generalization,hupkes2020compositionality,kim2020cogs,
keysers2020cfq}. Strong synthetic-benchmark accuracy supports a
compositional interpretation only if simpler rules cannot recover the
labels \cite{geirhos2020shortcut}. Related synthetic graph and chain tasks
show the same pattern: models on LEGO-style chains, path-star graphs, and
automata find shortcuts avoiding the intended computation
\cite{zhang2022lego,bachmann2024pitfalls,liu2022shortcuts}, Transformers on
graph search struggle as graphs grow \cite{saparov2024search}, and other
work studies how depth, looping, and extended training affect multi-hop and
length generalization
\cite{sanford2024logdepth,wang2024grokked,fan2024looped,csordas2021devil,
petty2024depth}.

Rather than proposing a model or training method, we show one benchmark's
labels can be recovered by counting entities, then test whether learned
solutions reach longer queries once that cue is controlled -- the same
concern known for text datasets, where multi-hop questions can often be
answered without multi-hop reasoning
\cite{min2019compositional,jiang2019avoiding,chen2019understanding} and
inference datasets contain annotation artifacts input-only baselines
exploit \cite{gururangan2018annotation,poliak2018hypothesis}. The counting
rule is such a baseline, and query switching and endpoint rewiring act as
contrast sets \cite{gardner2020contrast}: switching the query changes the
answer on a fixed graph, rewiring changes it while entity counts stay
fixed. LLM graph benchmarks use the same edge-list inputs
\cite{wang2023nlgraph,fatemi2024talk}, so we reuse these families to probe
prompting sensitivity in two pretrained LLMs, and audit NLGraph's
cycle-detection slice for count-only label sufficiency, without implying
counting is invalid for its graph family.

\subsection{Positional encodings and extrapolation}

The original Transformer uses sinusoidal positional encodings
\cite{vaswani2017attention}, with relative-position representations as
another formulation \cite{shaw2018self}; RoPE encodes relative offsets
through rotations \cite{su2024roformer} and ALiBi adds distance-dependent
attention biases \cite{press2022train}. Positional encodings affect length
generalization in small controlled tasks and LLMs
\cite{anil2022exploring,kazemnejad2023impact}, and randomizing positions
during training has been proposed to improve extrapolation
\cite{ruoss2023randomized}. Our offset experiment applies a related
intervention to a benchmark that retains the frequency shortcut, testing
position coverage rather than whether randomization solves compositional
generalization.

\subsection{Attention as evidence about computation}

Attention weights are useful observables, but a summary of them is not
automatically a faithful explanation of a model's computation
\cite{jain2019attention,wiegreffe2019attention,serrano2019attention,
hahn2020theoretical,elhage2021mathematical}; we treat EAR as a secondary
diagnostic only.

\section{Tasks and Experimental Setup}

\subsection{Controlled Chain-Following (CCF) task construction}

\begin{figure*}[t]
\centering
\begin{tikzpicture}[
  font=\small\color{nInk},
  ent/.style={circle,draw=nInk,thick,minimum size=8.5mm,inner sep=1pt,fill=white},
  startent/.style={ent,draw=nSlateLine,fill=nSlate},
  ans/.style={ent,draw=nSageLine,fill=nSage},
  dis/.style={ent,draw=nClayLine,fill=nClay},
  chip/.style={draw=nInk!50,rounded corners=2pt,minimum width=11mm,minimum height=6mm,
    inner sep=1pt,fill=nStone},
  one/.style={chip,thick,draw=nInk,fill=nSand},
  edge/.style={-{Stealth[length=2.4mm]},thick,draw=nInk},
  panel/.style={draw=nSlateLine,rounded corners=3pt,thick,fill=nSlateBg}
]
\path[panel] (0,-0.3) rectangle (8.2,4.1);
\node[font=\bfseries] at (4.1,3.7) {(a) Original chain};
\node[startent] (a0) at (1.5,2.5) {$e_0$};
\node[ent] (a1) at (4.1,2.5) {$e_1$};
\node[ans] (a2) at (6.7,2.5) {$e_2$};
\draw[edge] (a0) -- (a1);
\draw[edge] (a1) -- (a2);
\node[font=\scriptsize,text=nSlateLine] at (1.5,3.15) {start};
\node[font=\scriptsize,text=nSageLine] at (6.7,3.15) {answer};
\node[chip] (ac0) at (1.5,1.3) {$\times 2$};
\node[chip] (ac1) at (4.1,1.3) {$\times 2$};
\node[one] (ac2) at (6.7,1.3) {$\times 1$};
\draw[nInk!40,dotted] (a0) -- (ac0);
\draw[nInk!40,dotted] (a1) -- (ac1);
\draw[nInk!40,dotted] (a2) -- (ac2);
\node[align=center] at (4.1,0.3)
  {The answer $e_2$ is the only entity that occurs once.};

\path[panel] (8.6,-0.3) rectangle (18.1,4.1);
\node[font=\bfseries] at (13.35,3.7) {(b) Add an irrelevant edge $u\!\to\!v$};
\node[startent] (b0) at (9.8,2.5) {$e_0$};
\node[ent] (b1) at (11.5,2.5) {$e_1$};
\node[ans] (b2) at (13.2,2.5) {$e_2$};
\node[dis] (u) at (15.4,2.5) {$u$};
\node[dis] (v) at (17.0,2.5) {$v$};
\draw[edge] (b0) -- (b1);
\draw[edge] (b1) -- (b2);
\draw[edge] (u) -- (v);
\node[font=\scriptsize,text=nSlateLine] at (9.8,3.15) {start};
\node[font=\scriptsize,text=nSageLine] at (13.2,3.15) {answer};
\node[font=\scriptsize,text=nClayLine] at (16.2,3.15) {irrelevant};
\node[chip] (bc0) at (9.8,1.3) {$\times 2$};
\node[chip] (bc1) at (11.5,1.3) {$\times 2$};
\node[one] (bc2) at (13.2,1.3) {$\times 1$};
\node[one] (bcu) at (15.4,1.3) {$\times 1$};
\node[one] (bcv) at (17.0,1.3) {$\times 1$};
\draw[nInk!40,dotted] (b0) -- (bc0);
\draw[nInk!40,dotted] (b1) -- (bc1);
\draw[nInk!40,dotted] (b2) -- (bc2);
\draw[nInk!40,dotted] (u) -- (bcu);
\draw[nInk!40,dotted] (v) -- (bcv);
\node[align=center] at (13.35,0.3)
  {The answer is no longer uniquely identified by counting.};
\end{tikzpicture}
\caption{Entity counts in CCF's original-chain task and distractor probe.
Counts include edge endpoints and the start entity, but not QUERY. In (a), the
answer is the only singleton; the irrelevant edge in (b) creates three
singletons, so counting no longer identifies it.}
\label{fig:counting-shortcut}
\end{figure*}
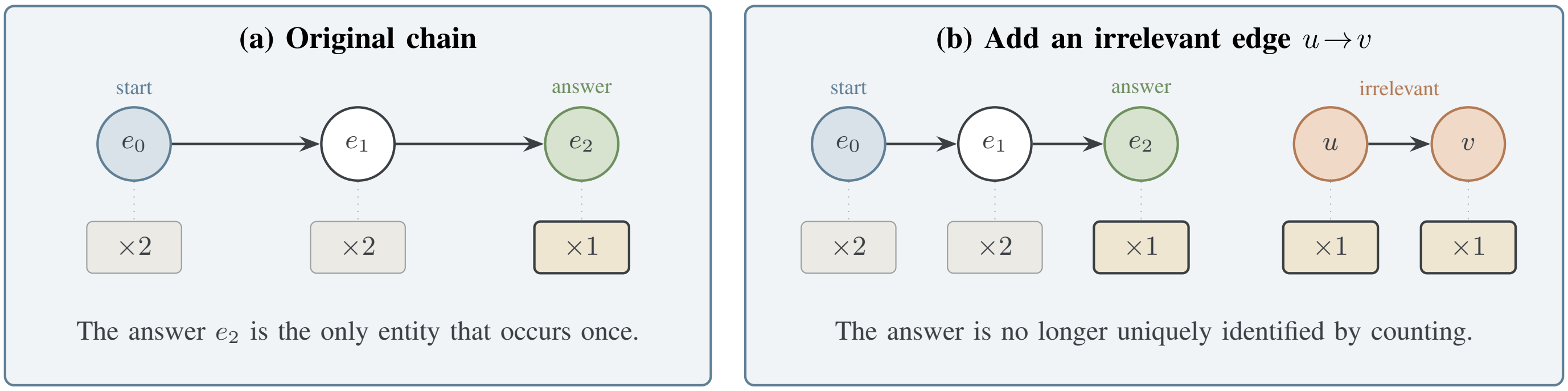

We construct a synthetic dataset, Controlled Chain-Following (CCF), with three
task variants: original-chain, two-hop, and fixed-layout query-distance.
We also evaluate on the cycle-detection task from NLGraph.

An original-task example contains $d$ shuffled directed edges forming a chain
$e_0\!\to e_1\!\to\cdots\to e_d$, followed by the start entity $e_0$ and a
query token; the prediction target is the sink $e_d$. Models were trained on
depths $d\in\{1,2,3\}$ and evaluated at depths 4--10. In the controlled tasks
below, queries can start at internal nodes, so we describe difficulty by the
\emph{query distance}: the number of edges from the queried entity to the sink
(equal to $d$ when the query is the chain start). We use \emph{depth} for the
original task and \emph{query distance} for the controlled tasks.

The intended computation is relational composition. However, $e_0$ occurs
as an edge source and again as the start entity, each internal chain entity occurs
once as a target and once as a source, and $e_d$ occurs only once. The target
is consequently the unique singleton in the input. Shuffling edge order
removes a positional-order shortcut but does not remove this frequency
shortcut. A classifier can in principle identify the endpoint by counting
entity occurrences, without recovering or composing the directed edges.
Thus this benchmark's input-output mapping has a shortcut solution with
the same labels as the intended chain-following solution.

Figure~\ref{fig:counting-shortcut} illustrates why the original labels admit
this shortcut and how distractor edges create additional singleton
candidates. A deterministic baseline makes the implication explicit: count each
entity in the edge endpoints and the additional start-entity token, ignoring
the QUERY delimiter, then return the unique entity that occurs once. This
parameter-free scan attains 100\% accuracy on the original generator by
construction, including at the tested extrapolation depths. A
bag-of-entity-counts logistic regression trained on depths 1--3 (4,000
examples each) also reaches 100\% accuracy at every depth from 1 to 10 (1,000
test examples each), so the cue is learnable from entity counts alone. Each
entity is represented by indicators for occurring once and for occurring twice
or more (absent is the baseline), together with a one-hot indicator of the
queried entity. Such an input-only baseline is in the spirit of partial-input
baselines for dataset artifacts \cite{gururangan2018annotation,
poliak2018hypothesis}. Neither baseline is evidence about the Transformer
checkpoints or about which rule an individual model uses; they show that the
original labels do not require chain composition.

This issue is distinct from ordinary overfitting. It is present in every
example by construction and does not require memorizing particular
instances. The distinction matters because a model can achieve perfect
in-distribution accuracy while learning a rule that is invalidated by adding
otherwise irrelevant entities. It also means that the original train and
test accuracies cannot be interpreted as a direct measurement of
multi-hop reasoning.

\subsection{Model and optimization}

The models are encoder-only Transformers (width 128, four attention heads,
four layers, feed-forward width 512) with a linear head on the query-token
representation; positional variants are learned absolute, sinusoidal,
RoPE, and ALiBi. The original comparison uses cosine annealing
\cite{loshchilov2016sgdr} and AdamW \cite{loshchilov2017decoupled} with
learning rate $3\times10^{-4}$, weight decay $10^{-4}$, gradient clipping
at norm 1, batch size 128, and 40 epochs on 4,000 training examples per
depth 1--3 (1,000 test examples per reported depth). The original
comparison and offset experiment use five seeds (7, 13, 42, 99, 2024),
reporting mean and SD across seeds; the EAR regression uses the learned,
RoPE, and ALiBi runs, and the offset experiment covers learned,
sinusoidal, and RoPE.

\subsection{Experiments and decision criteria}
\label{sec:experiments}

The experiments are grouped by the check they serve. The shortcut probe and
the baselines above address Check 1 (task validity). The distractor pilot, the
two-hop task, the endpoint-only depth extension, and the matched supervision
ablation address Check 2 (held-out acquisition). Auxiliary supervision
addresses Check 3 (controlled extrapolation). The exploratory LLM audit uses the
controlled task families to test prompting sensitivity; the models are not
trained, so it has no acquisition gate. Random-offset training and the EAR
regression are secondary analyses of the original task. Unless noted
otherwise, each trained cohort below follows the same frozen rule: every run
must clear 95\% per-condition accuracy on held-out validation, then on test,
before any deeper or out-of-distribution prediction is unlocked, with no
seed replacement and every seed reported.

\subsubsection{Checkpoint shortcut probe (Check 1)}
Without retraining, we evaluate depth-1 chains with zero, one, or two
distractor edges and depth-2 chains with zero or one distractor edge. The
distractors use fresh entities, and all tokens stay within the trained
position range. Each distractor edge contributes a singleton source and a
singleton sink, so we compare against two references: uniform choice among
sinks ($1/2$ and $1/3$ for one and two distractors) and uniform choice among
singleton candidates ($1/3$ and $1/5$). We record accuracy and the categories
of incorrect predictions.

\subsubsection{Fixed-layout distractor pilot (Check 2)}
We also train on a 28-token task with 13 edges: one target chain and three
disjoint distractor chains (query at position 27, four sinks so sink
guessing gives $1/4$), removing the unique-singleton cue without changing
the query position.

\subsubsection{Controlled two-hop acquisition (Check 2)}
\label{sec:twohop-method}
The follow-up keeps the same encoder but uses two disjoint chains
$A\to B\to C$ and $D\to E\to F$. Four shuffled edges, a queried start, and
QUERY give ten non-padding tokens; queries start at $A$ or $D$, so the query
distance is 2 (the \emph{two-hop} task). Each group contains both start queries
on the original graph and on a rewired graph with $B\to F$ and $E\to C$.
Rewiring preserves entity counts, source/destination multisets, sinks, and
the query but changes the answer; switching the query preserves the graph but
also changes the answer. A histogram-only or query-independent rule is limited
to 50\% on these pairs.

All four variants of a group share an edge permutation and stay in one split.
We reserve 2,000 validation and 2,000 test groups (8,000 examples each);
training uses fresh groups excluding both, and all 64 entity symbols occur in
training, so this tests held-out graph instances, not unseen vocabulary.

A direct 10,000-step development pair failed, motivating a curriculum (5,000
one-hop steps, 5,000 mixed, 10,000 two-hop-only; dropout 0.1, 200 warmup
steps, constant rate after), 640,000 distinct groups per run. We froze this
for five confirmation seeds per encoding (7, 13, 42, 99, 2024), shared initial
weights and training streams within pairs, and evaluated the final
20,000-step checkpoint (four conditions per run; test groups unused for
configuration or checkpoint selection).

\subsubsection{Endpoint-only depth extension (Checks 2 and 3)}
\label{sec:depth-method}
To separate query distance from sequence length, we use two disjoint
five-edge chains: ten shuffled edges, an internal query node, and QUERY give
22 non-padding tokens at every query distance, with query and readout positions fixed
at 20 and 21. Every queried node has one incoming and one outgoing edge, so
moving from distances 1--2 to 3--4 changes neither graph size, root-node
status, nor multiplicity. The same query-switch and rewiring controls apply.
Five-edge paths appear in training; only the longer query-to-sink distances
are withheld.

Fresh models train 5,000 one-hop steps then an equal mixture of query
distances 1 and 2. A 30,000-step development pair failed the two-hop
criterion for RoPE; 50,000 steps passed for both, so we froze that budget for
five confirmation seeds with paired initial weights and training streams (1.6
million fresh groups/run, new disjoint 2,000-group validation/test sets).

\subsubsection{Auxiliary supervision and fresh confirmation (Check 3)}
\label{sec:aux-method}
After the endpoint-only cohort failed its gate, two curriculum revisions also
failed their first development pair. We retained those attempts and tested
edge-local auxiliary supervision on the same five-edge task, without adding
parameters. With $y$ the correct sink, $x_i$ the input token at position $i$,
$z_i$ the existing vocabulary classifier at position $i$'s final hidden
state, and source/destination pairs at positions $2j,2j+1$ (QUERY at 21), the
objective is $\mathcal{L}=\operatorname{CE}(z_{21},y)
+\frac{0.5}{10}\sum_{j=0}^{9}\operatorname{CE}(z_{2j},x_{2j+1})$: the first
term trains the endpoint prediction, and the sum asks the model to predict
each source position's edge destination (already in the input), averaged
over the ten edges and weighted by 0.5; inference uses only the QUERY
prediction. This is additional supervision on edges along longer paths, not
a curriculum-only change, though end-to-end distances 3--4 are not supervised.

The endpoint schedule is unchanged (5,000 one-hop steps, then balanced query
distances 1/2 to step 50,000), with separate disjoint 2,000-group
development, confirmation, and locked-test sets. The auxiliary weight was
fixed before development; after all three development pairs passed, we
froze the protocol and ran five fresh confirmation pairs (seeds 1103, 2207,
3301, 4409, 5501), with no test outcome informing tuning.

\subsubsection{Matched supervision ablation (Check 2)}
\label{sec:matched-method}
To isolate the acquisition effect of local supervision, we froze a separate
20-run study: five fresh seeds (16001, 16007, 16033, 16057, 16061), two
encodings, auxiliary weights 0 and 0.5. Within each encoding/seed pair,
initial weights, training examples, dropout streams, optimizer, curriculum,
and the (unretuned) 50,000-step budget are matched; only the loss weight
changes. Validation and test each reserve 2,000 new graph groups, disjoint
from each other and the 10,000 previously reserved groups (training excludes
all 14,000). Outcomes are paired validation accuracy over distances 1--2,
minimum condition accuracy, and acquisition passes, over eight conditions
per run, with no successful subset selected.

\subsubsection{Pretrained LLM audit on CCF (exploratory)}
We also prompt two locally stored open models, Qwen2.5-7B-Instruct and
Gemma-3-4B-it (bf16, greedy decoding, no examples, no training), with the
edge list as text using entity names N00--N63, asking for the last entity
reached from the query (the sink on every task). Since the models are
zero-shot, there is no acquisition gate: the experiment reuses the same task
families to test prompting sensitivity, and its results are exploratory. The
data are 300 original chains at depths 1, 2, 3, 4, 6, 8, 10; 500 controlled
two-hop groups (2,000 examples); and the fixed 22-token task with 250 groups
(1,000 examples) per query distance 1--4. A \emph{direct} prompt asks for
only the final entity (fixed before any model was run); after seeing Gemma
often stop after one hop, we added a \emph{step-by-step} prompt asking for
the path then a final answer line, on the same data, so the contrast between
prompts is post hoc. The step-by-step budget (400 tokens, raised from 200
after a 12-prompt truncation test) and its parser (any ``final answer''
phrase followed by an entity name) were set before the full run. Both
prompts are reported, neither selected by score, and unparsable outputs
count as errors (at most 4.5\% in any cell). Repeating both prompts with
names replaced by random vowel-free consonant pairs (e.g.\ CZ, KJ) tests
robustness to the identifiers; unparsable outputs reach 14.9\% in one cell
there (Gemma, distance 1).

\subsubsection{External benchmark audit (label sufficiency, exploratory)}
We audit the official NLGraph cycle task \cite{wang2023nlgraph}, pinned to
repository commit \texttt{a369f32}. We parse all 1,150 graphs, independently
verify labels by adjacency traversal, and test the rule $m\geq n$ for $m$
edges and $n$ nodes. On all 191 official test questions, both LLMs answer
either directly (Yes/No) or step by step (ending with a final Yes/No line),
using greedy decoding, batch size 8, and a common 512-token cap for both
prompts; unparsable answers are errors. We inspected connectivity and
cycle baselines, including
test labels, before selecting this task, but froze prompts, parsing, and
decoding before these LLM runs. This is an exploratory audit of label
sufficiency on an external task, not an untouched confirmatory test or a
validation of all three checks. A later follow-up reruns the step-by-step
prompt at a 2048-token cap (unchanged otherwise) to test whether the
512-token cap, rather than cycle-detection ability, explained the low
scores (Section~\ref{sec:nlgraph-results}).

\subsubsection{Random-offset training}
Each training example is placed at a random left offset in the same
22-token array (uniform on $0,\ldots,22-n$ for $n$ non-padding tokens);
evaluation always uses offset zero, as in the original layout. Original and
offset conditions share the five seed labels and test examples, though
training chains are not paired one-to-one since sampling offsets consumes
extra random draws. This retains the frequency shortcut while broadening
positional exposure.

\section{Results}

We separate task validity, held-out acquisition, and controlled extrapolation,
then examine exploratory LLM prompting and external-task results. Position
exposure and EAR provide secondary diagnostics, not substitutes for these checks.
Table~\ref{tab:overview} previews every experiment, the check it serves, and
its outcome, before the detailed results below.

\begin{table*}[t]
\centering
\caption{Overview of experiments, the check each serves, and its outcome.
Section references point to the full results. ID: in-distribution. OOD:
out-of-distribution (deeper query distance).}
\label{tab:overview}
\small
\setlength{\tabcolsep}{4pt}
\begin{tabular*}{\textwidth}{@{\extracolsep{\fill}}p{0.21\textwidth}p{0.1\textwidth}p{0.6\textwidth}c@{}}
\toprule
Experiment & Check & Outcome & \S \\
\midrule
Checkpoint shortcut probe & 1 (validity) & Singleton counting solves original CCF at every depth; 1--2 distractor edges drop accuracy to 21--50\%. & \ref{sec:validity-check} \\
Fixed-layout distractor pilot & 2 (acquisition) & Fails 0.95 ID gate (1 seed/encoding); motivates the smaller task below. & \ref{sec:acquisition-check} \\
Controlled two-hop task & 2 (acquisition) & $\geq$99.9\% in all 5 seeds, both encodings; switch/rewiring controls rule out count-only solutions. & \ref{sec:twohop-results} \\
Endpoint-only depth extension & 2, 3 & Fails 10-run ID gate (2/10 seeds fail, 1 per encoding); OOD distances 3--4 stay locked. & \ref{sec:depthgate} \\
Matched supervision ablation (confirmatory) & 2 (acquisition) & Aux.\ loss raises acquisition passes 2/5$\to$5/5 (learned), 4/5$\to$5/5 (RoPE); OOD stays locked (weight-0 arm fails 4/10). & \ref{sec:matched-results} \\
Auxiliary supervision cohort & 3 (extrapolation) & Passes 10-run ID gate, all seeds/encodings; OOD falls from $\sim$100\% (dist.\ 2) to 24--32\% (dist.\ 3--4). & \ref{sec:aux-results} \\
Matched extrapolation follow-up (exploratory) & 3 (extrapolation) & Post-hoc reuse of matched checkpoints on pre-specified OOD split: no reliable benefit (3/6 pairs up, 3/6 down). & \ref{sec:matched-extrap-followup} \\
Layer-count ablation (8 vs.\ 4 layers) & 3 (extrapolation) & All 10 runs pass ID gate; depth helps learned (25.0$\to$33.4\%) but hurts RoPE (31.8$\to$11.5\%) -- no consistent benefit from increased depth. & \ref{sec:depth-ablation} \\
Pretrained LLM audit on CCF (exploratory) & elicitation & Step-by-step adds 57--94 points over direct at distance 4; shifts up to 24 points under renamed entities. & \ref{sec:llm-results} \\
NLGraph cycle audit (exploratory) & label sufficiency & Count rule recovers all 191 test labels; a valid connected-graph invariant, not an annotation artifact. & \ref{sec:nlgraph-results} \\
Random-offset training & secondary & Closes $\sim$69\% of the depth-10 learned-vs-RoPE gap (learned's own gain is $\sim$75\% of that gap); shortcut still present. & \ref{sec:offset-results} \\
EAR regression (ancillary) & ancillary & Redundant with depth$\times$encoding (VIF 49); unused as evidence elsewhere. & \ref{sec:ear-results} \\
\bottomrule
\end{tabular*}
\end{table*}

\subsection{Check 1: task validity}
\label{sec:validity-check}

The original benchmark does not pass. As Figure~\ref{fig:counting-shortcut}
shows, the original labels let a model recover the sink by counting entity
occurrences instead of following edges, because the sink is the only entity
that occurs once; adding an irrelevant edge breaks that uniqueness without
changing which edges must be followed. The distractor conditions test this
directly. Without distractors, five-seed checkpoints are accurate (at least
99.97\%; 99.97\% for learned positions at depth 2 and 100.00\% elsewhere).
Adding one or two irrelevant edges lowers accuracy to 21--50\%, near uniform
guessing among sinks or among the once-appearing candidates. Distractors use fresh entities and keep every token
in the trained position range, so the drop reflects the extra candidates, not
unseen positions. Table~\ref{tab:predictioncategories} reports every distractor
condition; the sink and singleton references are theoretical uniform-guessing
rates, not trained baselines.

\subsubsection{Encoding-associated prediction profiles}

The encodings have different prediction profiles (Table~\ref{tab:predictioncategories}).
Learned-position checkpoints never predicted a distractor source (0 of 10,000
examples per condition); all their errors were distractor sinks. RoPE assigned
25--36\% of predictions to distractor sources. Learned-position accuracy is
near the sink-only guessing reference (50\% with one distractor, 33\% with two);
RoPE is closer to guessing among all singletons (33\% and 20\%). These
descriptive comparisons establish different shortcut-sensitive profiles, not
the models' internal algorithms.

\begin{table*}[t]
\centering
\caption{CCF original-chain checkpoint predictions with $k\geq1$ distractors
(mean \% $\pm$ SD, five seeds, 2,000 examples/seed/condition). Distractor
columns aggregate predicted nodes of the indicated type.}
\label{tab:predictioncategories}
\small
\setlength{\tabcolsep}{4pt}
\begin{tabular*}{0.7\textwidth}{@{\extracolsep{\fill}}cclrrr@{}}
\toprule
Depth & $k$ & Encoding & Correct target & Distractor sink(s) &
Distractor source(s)\\
\midrule
$1$ & 1 & Learned & $47.71\%\pm0.47$ & $52.29\%\pm0.47$ & $0.00\%\pm0.00$\\
$1$ & 1 & RoPE & $38.69\%\pm2.88$ & $36.26\%\pm2.23$ & $25.05\%\pm0.78$\\
\addlinespace
$1$ & 2 & Learned & $33.77\%\pm0.83$ & $66.23\%\pm0.83$ & $0.00\%\pm0.00$\\
$1$ & 2 & RoPE & $21.01\%\pm0.70$ & $42.81\%\pm0.96$ & $36.18\%\pm0.72$\\
\addlinespace
$2$ & 1 & Learned & $49.53\%\pm0.94$ & $50.47\%\pm0.94$ & $0.00\%\pm0.00$\\
$2$ & 1 & RoPE & $35.61\%\pm1.59$ & $34.52\%\pm1.31$ & $29.85\%\pm0.91$\\
\bottomrule
\end{tabular*}
\par\smallskip
{\scriptsize Rows need not sum to 100\%: other incorrect predictions are
omitted, and rounding may also affect row totals.}
\end{table*}

The probe compares separately generated examples rather than paired edits of
identical chains, and the conditions change sequence length within the trained
range. Together with the counting rule, it shows why accuracy on the original
benchmark alone cannot establish chain following.

\subsection{Check 2: held-out acquisition}
\label{sec:acquisition-check}

Removing the counting cue is necessary but not sufficient for learning. The
13-edge/four-sink pilot failed to generalize even after raising training to
120 epochs on 8,000 examples per
depth (three times the epochs, twice the data, of the original budget):
training accuracy reached 1.000 (learned) and 0.995 (RoPE), but held-out ID
accuracy was only 0.243 and 0.118 (one seed/encoding), near or below the
0.25 sink-guessing reference -- consistent with memorization or optimization
failure that a single seed cannot separate. Both runs fail the 0.95 ID gate,
so no OOD comparison is meaningful on this task version; we use it only to
motivate the smaller two-hop task, which was learned in every seed.

\subsubsection{Both encodings learn the smaller controlled task}
\label{sec:twohop-results}

With the curriculum, both encodings pass the ID gate in all five seeds
(Table~\ref{tab:twohop}); a direct 10,000-step development run without it
had stalled at chance (0.49975/0.50075), motivating
Section~\ref{sec:twohop-method}'s curriculum, though differing budgets make
this a development history rather than an estimate of its benefit.

\begin{table}[t]
\centering
\caption{CCF two-hop test results (\%), same 2,000 held-out groups (8,000
examples); SD across five seed pairs. ``All four'' requires both queries on
both graph variants correct.}
\label{tab:twohop}
\footnotesize
\setlength{\tabcolsep}{3pt}
\begin{tabular*}{\columnwidth}{@{\extracolsep{\fill}}lrr@{}}
\toprule
Seed / summary & Learned & RoPE\\
\midrule
7 & 100.0000 & 100.0000\\
13 & 100.0000 & 99.9125\\
42 & 100.0000 & 99.9625\\
99 & 100.0000 & 100.0000\\
2024 & 99.9750 & 99.9125\\
\midrule
Mean $\pm$ SD & $99.9950\pm0.0112$ & $99.9575\pm0.0438$\\
All four, mean & 99.9800 & 99.8600\\
Worst test condition & 99.9500 & 99.8500\\
Runs passing ID gate & 5/5 & 5/5\\
\bottomrule
\end{tabular*}
\end{table}

All ten confirmation runs pass on validation and test. Mean both-correct rates
are 99.990\% (learned) and 99.915\% (RoPE) for query-switch pairs and 99.990\%
and 99.930\% for rewiring pairs, so predictions track answer changes that a
histogram-only or query-independent rule cannot resolve. The
bag-of-entity-counts classifier, trained on 20,000 groups, reaches 32.3\%
accuracy on the 2,000 held-out groups. Its count and query features are
identical within each rewiring pair although the correct endpoint changes,
which caps its accuracy at 50\% on these balanced pairs and makes
all-four-correct impossible by construction. The measured accuracy is close to
the 33.3\% rate of choosing uniformly among the three singleton entities,
though that does not mean the classifier guesses uniformly.

One-hop validation accuracy declines during final two-hop-only training
(36.4--75.5\% across learned runs and 44.1--71.6\% across RoPE runs), so we
describe these checkpoints as two-hop solvers rather than general variable-hop
executors. Differences between encodings near the ceiling are descriptive. This
completes Check 2 for the smaller task; longer query distances are examined in
Check 3.

\subsubsection{Endpoint-only training is seed-dependent on the larger task}
\label{sec:depthgate}

On the larger task, the 50,000-step development pair passed ID validation, but
only four of five confirmation seeds passed the eight-condition ID gate for each
encoding. Learned seed 13 solves one-hop queries but stays at 49.9125\% on
two-hop queries, with no validation group having all four variants correct;
RoPE seed 99 reaches 67.15\% two-hop accuracy and 27.25\% all-four correctness.
All runs retain strong one-hop performance (99.8875--100\%), unlike the final
two-hop-only phase of the smaller task. The cohort therefore fails its frozen
acquisition gate, so its ID test and distance-3/4 scores remain unevaluated;
all ten runs, including the failures, are retained and no seed was replaced.

\subsubsection{Local supervision improves acquisition in a matched comparison}
\label{sec:matched-results}
Table~\ref{tab:matched} measures acquisition only: validation accuracy at the
trained query distances 1--2. It does not by itself show whether the benefit
extends to longer, held-out distances, which Check 3 and
Section~\ref{sec:matched-extrap-followup} evaluate separately. Within that
scope, adding local supervision brings acquisition to 5/5 seeds for both
encodings. In this fresh matched ablation, endpoint-only
training passes the eight-condition validation gate in 2/5 learned-position
runs and 4/5 RoPE runs. Mean paired accuracy changes are $+13.93\pm12.87$
percentage points for learned positions and $+1.43\pm2.22$ for RoPE (sample SD
across five pairs); the RoPE differences include two small negative values, so
the gain is not uniform across seeds.

\begin{table}[t]
\centering
\caption{CCF fixed-layout supervision ablation: validation accuracy (\%)
over distances 1--2 (2,000 groups/distance), auxiliary weights 0 vs.\ 0.5.
Passes require $\geq$95\% in every condition, not just high mean accuracy.}
\label{tab:matched}
\footnotesize
\setlength{\tabcolsep}{3pt}
\begin{tabular*}{\columnwidth}{@{\extracolsep{\fill}}lrrrr@{}}
\toprule
& \multicolumn{2}{c}{Learned} & \multicolumn{2}{c}{RoPE}\\
Seed & 0 & 0.5 & 0 & 0.5\\
\midrule
16001 & 99.98 & 100.00 & 98.49 & 99.78\\
16007 & 74.88 & 99.91 & 98.04 & 99.88\\
16033 & 75.02 & 100.00 & 95.05 & 99.96\\
16057 & 80.45 & 100.00 & 99.60 & 99.57\\
16061 & 99.92 & 99.99 & 99.72 & 98.85\\
\midrule
Mean & 86.05 & 99.98 & 98.18 & 99.61\\
Sample SD & 12.89 & 0.04 & 1.89 & 0.45\\
Passes & 2/5 & 5/5 & 4/5 & 5/5\\
\bottomrule
\end{tabular*}
\end{table}

Because initial weights, training examples, splits, and schedule are matched,
the comparison isolates the loss and replaces the earlier comparison across
cohorts with different seeds and splits. The benefit holds under this recipe,
with five pairs per encoding, so we report paired differences without
significance tests. By the frozen rule that all 20 runs must pass validation,
the matched ID and deeper tests stay locked, including for the successful
auxiliary arms. Extrapolation is therefore evaluated in the separate auxiliary
cohort of Check 3; Section~\ref{sec:matched-extrap-followup} reports a
post-hoc, explicitly exploratory look at this same matched cohort's deeper
distances, using its already-trained checkpoints.

\subsubsection{Matched extrapolation follow-up (exploratory, post hoc)}
\label{sec:matched-extrap-followup}
The frozen rule above permanently locks this cohort's distance-3/4 test (the
aux-weight-0 arm fails ID \emph{validation} on 4 of its 10 runs, matching
Table~\ref{tab:matched}).
We therefore evaluated the same 20 already-trained checkpoints, read-only,
on the exact distance-3/4 split the frozen protocol pre-specifies but never
generated, reporting every run including the ID-gate failures.

Sixteen of twenty runs individually pass ID test, but since all 4 failures
are in the aux-weight-0 arm, only 6 of the 10 pairs have \emph{both} arms
passing -- where the contrast is not confounded by one arm's failure to
learn the task at all (the other 4 pairs have only their weight-0.5 arm
passing). Averaging distance-3/4 accuracy within
each of these six pairs,
the weight-0.5 arm changes accuracy by $+4.6$, $-29.6$, $-9.0$, $-9.4$,
$+18.2$, and $+1.0$ points relative to its matched weight-0 counterpart
(three up, three down; mean $-4.0$). This conditions on which runs
happened to pass ID, so it is secondary and hypothesis-generating, not
confirmatory; it suggests the auxiliary loss's benefit is specific to
acquisition reliability, not extrapolation -- unlike the acquisition
result in Table~\ref{tab:matched}, there is no consistent direction here.
One run (learned, seed 16057, weight 0.5) reaches 100\% ID accuracy at
distances 1--2 yet 0\% at distances 3--4, with zero exact matches across
all 8{,}000 examples. Its errors are not a collapse onto one output or onto
out-of-graph entities (99.96\% name an entity from that example's own edge
list); predictions instead spread near-uniformly over the graph's entities
regardless of whether that entity is ever an edge destination, unlike the
correct answer, which always is.

\subsection{Check 3: controlled extrapolation}
\label{sec:aux-results}

Models that pass acquisition lose most of their accuracy at query distances 3
and 4. The auxiliary-supervised cohort, which receives supervision on every
local edge (Section~\ref{sec:aux-method}), passes every ID validation and test
condition in all five seeds of both encodings (minimum ID test condition
97.4\%). The predeclared deeper evaluation therefore covers the whole cohort
rather than a selected subset of successful runs. Table~\ref{tab:aux-depth} shows
that accuracy falls from near 100\% at distance 2 to roughly 24--32\% at
distances 3 and 4 for both encodings. All-four-correct rates fall to
1.92\%/7.02\% at distance 3 and 1.84\%/6.16\% at distance 4 (learned/RoPE).
The deeper means are below the 50\% two-sink reference, which is a
restricted-choice comparison: the implemented head has 64 entity outputs and
three special-token outputs and is not restricted to the two valid sinks. By
construction (Section~\ref{sec:depth-method}), every query distance uses the
same 22-token layout, with query and readout positions fixed at 20 and 21, so
graph size and token positions are identical at distances 1--4; moving from
distance 2 to 3--4 changes only which node is queried, not sequence length or
unseen positions. Each distance uses the same 2,000 test graphs with four
paired variants per graph.

\begin{table}[t]
\centering
\caption{CCF fixed-layout accuracy after edge-local auxiliary supervision
(mean $\pm$ SD, five seed pairs, \%). Graph, layout, and queried-node degree
are fixed across distances; only distances 1--2 are end-to-end supervised.}
\label{tab:aux-depth}
\footnotesize
\setlength{\tabcolsep}{4pt}
\begin{tabular*}{\columnwidth}{@{\extracolsep{\fill}}lcc@{}}
\toprule
Query distance & Learned & RoPE\\
\midrule
1 (ID) & $100.00\pm0.00$ & $99.93\pm0.13$\\
2 (ID) & $100.00\pm0.00$ & $99.25\pm0.90$\\
3 (held out) & $25.03\pm7.83$ & $31.77\pm7.79$\\
4 (held out) & $24.09\pm7.60$ & $29.98\pm6.79$\\
\bottomrule
\end{tabular*}
\end{table}

RoPE's deeper means are higher than the learned-position means, but an
exploratory paired bootstrap (resampling seed pairs and graph groups, 2,000
draws, shared indices across encodings and distances) gives RoPE-minus-learned
intervals of $[-2.87,19.74]$ percentage points at distance 3 and
$[-3.29,17.24]$ at distance 4. With five seed pairs we treat the difference
between encodings as unresolved; the shared generalization gap is the supported
result. These deeper results come from the auxiliary cohort, not the matched
ablation in Section~\ref{sec:matched-results}, and no tuning followed the
locked test evaluation.

\subsubsection{What the deeper-query errors predict}
\label{sec:error-categories}
To distinguish choosing the wrong endpoint from predicting something that is
not an endpoint, we categorize the saved distance-3/4 predictions after the
primary evaluation, without retraining, new predictions, or model selection.
Distance 3 and 4 patterns are nearly identical (within 1 point per cell), so
Table~\ref{tab:error-categories} reports distance 3 only; no special-token
predictions occurred.

\begin{table}[t]
\centering
\caption{CCF fixed-layout distance-3 errors: mean $\pm$ sample SD of each
seed's percentage of that seed's incorrect predictions. The two internal-node
rows (own vs.\ other chain) sum to the internal-node total.}
\label{tab:error-categories}
\footnotesize
\setlength{\tabcolsep}{4pt}
\begin{tabular*}{\columnwidth}{@{\extracolsep{\fill}}lcc@{}}
\toprule
Category & Learned & RoPE\\
\midrule
Wrong sink & $32.78\pm12.22$ & $44.90\pm15.49$\\
Internal node, own chain & $45.24\pm18.69$ & $37.92\pm16.89$\\
Internal node, other chain & $4.17\pm1.94$ & $10.21\pm5.68$\\
Root & $1.17\pm0.70$ & $2.47\pm2.11$\\
Outside graph & $16.65\pm4.33$ & $4.49\pm5.33$\\
\bottomrule
\end{tabular*}
\end{table}

About half the errors are internal-node outputs for either encoding, so the
accuracy drop is not merely confusion between two valid endpoints, and most
internal-node errors stay on the queried entity's own chain rather than the
other one -- though that category includes restating the query node itself,
so it does not by itself show partial traversal. The specific mechanism
(early stopping, a heuristic, or a learned distance-specific mapping) is
left for future work.

\subsubsection{Layer-count ablation: 8 vs. 4 layers}
\label{sec:depth-ablation}
To test whether the distance-3/4 drop reflects a depth/capacity limit rather
than a generalization failure, we trained an 8-layer version of the
auxiliary-supervised architecture (double the 4 layers used everywhere else
in this paper; same task, confirmation seeds, optimizer, curriculum, and
auxiliary weight). We applied the identical gate: all ten 8-layer runs had to
pass ID validation and then ID test (minimum condition accuracy
$\geq$99.85\% in every case) before any distance-3/4 prediction was
generated. Unlike every other cohort in this paper, no separate development
pilot preceded this ablation; the inherited 50,000-step recipe was reused
directly at the existing confirmation seeds, a disclosed deviation made to
keep the ablation cheap. All five seeds per encoding are reported regardless
of outcome.

All ten runs passed both ID gates. Table~\ref{tab:depth8} compares the
resulting distance-3/4 accuracy against the 4-layer cohort
(Table~\ref{tab:aux-depth}). Doubling depth does not uniformly help: learned
position accuracy rises from 25.0\% to 33.4\% at distance 3, while RoPE
accuracy falls from 31.8\% to 11.5\%, with one RoPE seed collapsing to 0.7\%
despite passing ID at $\geq$99.85\%. Added capacity therefore does not give a
consistent capacity-limited story: it does not close most of the gap for
either encoding, helps one and substantially hurts the other, and in the
worst RoPE seed coincides with near-total extrapolation failure in a model
that is, by every in-distribution measure, fully competent. Its training
log tracks the other four RoPE seeds step for step (loss, accuracy, no
late spike), so the collapse is not visible as an optimization failure.
These results
suggest an encoding-dependent generalization effect rather than a uniform
benefit from increased depth, though the experiment compares only two layer
counts. A four-layer encoder is, in principle, already deep enough to reach
distance 4 by pointer-doubling \cite{sanford2024logdepth}, so training only
on distances 1--2 not inducing a general composition algorithm is a more
precise framing than an outright capacity shortfall.

\begin{table}[t]
\centering
\caption{Query-distance 3/4 accuracy (\%): the manuscript's 4-layer cohort
(Table~\ref{tab:aux-depth}) vs. an 8-layer ablation on the same task and
confirmation seeds, mean $\pm$ sample SD across five seed pairs. All ten
8-layer runs pass the same ID gate as the 4-layer cohort before these
predictions are evaluated.}
\label{tab:depth8}
\footnotesize
\setlength{\tabcolsep}{3pt}
\begin{tabular*}{\columnwidth}{@{\extracolsep{\fill}}lcccc@{}}
\toprule
& \multicolumn{2}{c}{Learned} & \multicolumn{2}{c}{RoPE}\\
Layers & Dist. 3 & Dist. 4 & Dist. 3 & Dist. 4\\
\midrule
4 & $25.03\pm7.83$ & $24.09\pm7.60$ & $31.77\pm7.79$ & $29.98\pm6.79$\\
8 & $33.38\pm9.97$ & $32.27\pm9.75$ & $11.49\pm8.47$ & $10.73\pm8.14$\\
\bottomrule
\end{tabular*}
\end{table}

\subsection{Pretrained LLM audit on CCF (exploratory)}
\label{sec:llm-results}

The LLMs are evaluated zero-shot, so this audit tests prompting sensitivity
rather than applying an acquisition check, and the step-by-step prompt was
added after the direct-prompt results, so the contrast between prompts is
post hoc. The prompt changes the outcome strongly (Table~\ref{tab:llm}):
step by step, both models solve the two-hop task (99.95\% and 95.0\%, 99.8\%
and 83.8\% all-four-correct) and reach 95.7\% and 94.7\% at distance 4, far
above the trained models' 24--32\%; directly, they reach only 21.3\% and
0.8\%. Direct answers also show the counting rule does not describe their
behavior on the original task: Qwen falls from 100\% at depth 1 to 22.0\%
at depth 10 (the rule is exact at every depth), and Gemma falls from 99.7\%
to at most 5.7\% from depth 2 on -- a post-hoc check shows Gemma often
stopped after one hop, returning the query's immediate successor, in
59--88\% of original depth-2--10 answers and 81--83\% at distances 2--4
(Qwen: 4--13\%).

\begin{table}[t]
\centering
\caption{Zero-shot LLM accuracy (\%) on CCF with a direct or step-by-step (SbS)
prompt. ``All four'' requires both queries on both graph variants. Original:
300 chains per depth; two-hop: 2,000 examples; distance: 1,000 per distance.}
\label{tab:llm}
\footnotesize
\setlength{\tabcolsep}{3pt}
\begin{tabular*}{\columnwidth}{@{\extracolsep{\fill}}lrrrr@{}}
\toprule
& \multicolumn{2}{c}{Qwen2.5-7B} & \multicolumn{2}{c}{Gemma-3-4B}\\
& Direct & SbS & Direct & SbS\\
\midrule
Original, depth 4 & 44.7 & 79.3 & 5.7 & 95.7\\
Original, depth 10 & 22.0 & 65.7 & 0.0 & 99.0\\
Two-hop & 60.9 & 99.95 & 7.8 & 95.0\\
Two-hop, all four & 10.2 & 99.8 & 0.0 & 83.8\\
Distance 1 & 29.7 & 99.5 & 90.4 & 83.6\\
Distance 2 & 36.3 & 99.2 & 4.5 & 93.3\\
Distance 3 & 23.9 & 97.5 & 0.6 & 95.4\\
Distance 4 & 21.3 & 95.7 & 0.8 & 94.7\\
\bottomrule
\end{tabular*}
\end{table}

The comparison with the trained models is not like for like: the LLMs are
pretrained and generate many tokens, giving them serial computation a
four-layer classifier trained on distances 1--2 lacks. The exploratory
finding is that a score depends on how the model is elicited, so elicitation
should be reported with the score. The contrast survives a change of entity
names, but absolute levels do not: with random consonant-pair names,
distance-4 accuracy is 81.9\% (Qwen) and 87.1\% (Gemma) step by step against
25.4\% and 8.8\% directly, yet individual cells shift by up to 24 points.
The audit covers two models, two prompts, and two naming schemes.

\subsection{External label-sufficiency audit: NLGraph cycle detection}
\label{sec:nlgraph-results}

Node and edge counts solve all 1,150 official examples, including 191/191
test questions (Table~\ref{tab:nlgraph}): independent traversal confirms
every label, and every graph is connected and simple, so $m\geq n$ is
equivalent to containing a cycle (a connected acyclic graph has exactly
$n-1$ edges). The rule is thus a valid algorithm, not an annotation error,
but success on these labels cannot establish traversal; the equivalence
fails for disconnected graphs, where a cyclic component can coexist with
isolated nodes. The splits share 17 graphs with identical node IDs and edge
sets but different question strings, and we fit nothing on the training
split.

Both LLMs answer Yes to every direct question (52.9\%, matching the
constant-Yes baseline). Step-by-step accuracy is 34.0\% (Qwen) and 8.9\%
(Gemma), with 80 and 159 outputs exhausting the common 512-token cap and 78
and 159 lacking a parseable final answer -- budget- and format-limited
scores, not clean evidence that step-by-step prompting harms cycle
reasoning. Unlike the controlled chain tasks, this external task shows no
prompting gain under the frozen protocol, separating label sufficiency from
a particular prompted model's ability to exploit it.

\emph{Higher-budget follow-up (exploratory).} To test whether the 512-token
cap, rather than the models' cycle-detection ability, explains the low
step-by-step scores, we reran both models' step-by-step prompt with the cap
raised to 2048 tokens (4$\times$), unchanged otherwise. This removes nearly
all truncation (0/191 Qwen, 2/191 Gemma, down from 80 and 159) and almost all
unparsable outputs (0/191 and 2/191, down from 78 and 159). With the budget
confound removed, accuracy is 55.0\% (Qwen) and 51.8\% (Gemma): both within
2.2 points of the 52.9\% constant-Yes baseline and far below the count rule's
100\%. So the original low scores were not purely a truncation artifact
hiding real cycle-reasoning competence; once the models can finish answering,
step-by-step prompting still does not demonstrate cycle detection above a
trivial baseline on this task.

\begin{table}[t]
\centering
\caption{NLGraph cycle detection on all 191 official test questions. Accuracy
counts unparsable outputs as errors. All rows use greedy decoding; cap
denotes the token budget (512 or 2048, as labeled). SbS: step by step; cap
($n$): outputs reaching that budget without an end token.}
\label{tab:nlgraph}
\footnotesize
\setlength{\tabcolsep}{3pt}
\begin{tabular*}{\columnwidth}{@{\extracolsep{\fill}}lrrr@{}}
\toprule
Method & Accuracy (\%) & Unparsed ($n$) & Cap ($n$)\\
\midrule
Count rule $m\geq n$ & 100.0 & 0 & ---\\
Always Yes & 52.9 & 0 & ---\\
Qwen2.5-7B, direct & 52.9 & 0 & 0\\
Qwen2.5-7B, SbS (512 cap) & 34.0 & 78 & 80\\
Gemma-3-4B, direct & 52.9 & 0 & 0\\
Gemma-3-4B, SbS (512 cap) & 8.9 & 159 & 159\\
\addlinespace
Qwen2.5-7B, SbS (2048 cap) & 55.0 & 0 & 0\\
Gemma-3-4B, SbS (2048 cap) & 51.8 & 2 & 2\\
\bottomrule
\end{tabular*}
\par\smallskip
{\scriptsize The 2048-cap rows are an exploratory follow-up (cap changed
only). Raising it closes roughly a third to a half of each model's gap to
the count rule (Qwen: 66$\to$45 points; Gemma: 91$\to$48): truncation was a
real but partial confound.}
\end{table}

\subsection{Position exposure on the original task}
\label{sec:offset-results}

Training examples at depths 1--3 contain only 4, 6, or 8 non-padding tokens,
so the query token sits at positions 3, 5, or 7 only, and learned position
embeddings for positions 8--21 get no task-loss gradient; at test depths
4--10, real tokens occupy positions never seen in training (sinusoidal faces
the same shift; RoPE/ALiBi encode relative offsets instead). Randomizing
absolute offsets during training raises depth-10 accuracy (mean$\pm$SD,
five seeds) from $0.101\pm0.021$ to $0.328\pm0.196$ for learned embeddings,
$0.159\pm0.010$ to $0.366\pm0.023$ for sinusoidal, and $0.402\pm0.016$ to
only $0.421\pm0.035$ for RoPE (consistent with its relative-offset
invariance), under the same seeds, model, optimizer, and training-set size.
The learned model's own gain (0.227) equals about 75\% of the original
0.301 learned--RoPE gap; the gap itself closes by about 69\% (from 0.301
to 0.093), since RoPE also moves slightly. Learned-offset
results vary substantially by seed (0.082--0.483, despite ID accuracy
0.978--0.991), with initialization and sampled data confounded. Offsets
preserve both relative distances and the counting shortcut, isolating
neither relation following nor unseen relative distances (up to 21 at depth
10 vs.\ 7 in training); a factorial shortcut-by-exposure comparison is
future work.
\label{sec:ear-results}%
As a closing, skippable diagnostic: EAR (final-layer, head-averaged
query-token attention distance) is redundant with depth and encoding once
modeled together ($R^2$ change $7.9\times10^{-9}$, VIF 49) and its raw
correlation with accuracy is sign-unstable across groupings; we do not use
it as evidence elsewhere in this paper.

\section{Discussion and Limitations}

\subsection{Three checks, three different conclusions}

CCF separates the three checks: singleton counting invalidates the original
labels, controls support acquisition after the cue is removed, and accuracy
still falls on deeper queries. The NLGraph audit tests label sufficiency only;
its count invariant does not test acquisition or extrapolation.

The extrapolation result is for a four-layer encoder trained on distances 1--2
with local scaffolding supplying source--destination bindings through an
auxiliary edge objective. The mixed-distance cohort retains near-perfect
one-hop accuracy, so forgetting does not explain deeper-query failure, and
doubling depth to eight layers (Section~\ref{sec:depth-ablation}) raises
learned-position accuracy while lowering RoPE's, so the four-layer result
is not simply an under-capacity artifact. On the original task, RoPE falls
from 0.981 at depth 4 to 0.422 at depth 10, but this curve confounds depth
with unseen positions and distances; it establishes neither exact chain
following nor length-general counting.

\subsection{Implications for evaluating reasoning benchmarks}

Report task validity, held-out acquisition, and extrapolation separately:
test simple cues with counterfactuals, retain all seed outcomes and disclose
added supervision, then control other factors in extrapolation comparisons.
For pretrained models, report prompting and output failures too: the
57--94-point step-by-step gain at CCF distance 4 does not transfer to
NLGraph, even once the 512-token budget confound is removed.

\subsection{Limitations and future work}
\label{sec:followup}

\textbf{Scope.} The trained models are small encoder-only Transformers on
the synthetic CCF suite; external evidence covers one exploratory NLGraph
task, not the full benchmark. The LLM audit covers two open models, two
prompts, and two naming schemes; other model families, natural-language
names, prompt wordings, and a pre-specified prompt comparison are future
work.

\textbf{Acquisition.} The two-hop task used a development-selected
curriculum and the matched ablation an inherited, unretuned recipe, five
seed pairs per encoding each -- larger cohorts and recipe sweeps would
estimate failure rates more precisely.

\textbf{Extrapolation.} The auxiliary cohort (Section~\ref{sec:aux-method})
tests withheld query distances on familiar graph shapes with one
development-selected recipe and four-layer model; Section~\ref{sec:depth-ablation}'s
8-layer comparison skipped the development-pilot step and covers only one
deeper depth. A preregistered matched study, a wider depth sweep, training
on distances 1--3 and testing on 4--5, longer sequences, and unseen graph
sizes remain future work.

\textbf{Position exposure.} The offset experiment has five seeds, a variable
learned condition, and a retained counting shortcut; a full $2\times2$
shortcut-by-exposure comparison would show whether exposure matters the same
way when composition is required.

\section{Conclusion}

This study examined whether graph-reasoning scores support claims about the
computation a model performs. The checks above show that task validity,
held-out acquisition, and controlled extrapolation can each fail
independently, and that an external benchmark's labels can be recoverable
by a valid, shortcut-free invariant, as with NLGraph's count rule, which
still says nothing about traversal. Reporting these checks separately,
retaining all seed outcomes, disclosing added supervision, controlling
other factors in extrapolation comparisons, and reporting prompting and
output failures are concrete, low-cost steps toward benchmark scores that
actually support the reasoning claims made about them. The external audit
is limited to one exploratory NLGraph task, and the LLM comparisons are
prompt- and model-specific; broader benchmarks and pre-specified
comparisons remain important next steps.

\section*{Acknowledgment}
This research has been partially funded by the Lamarr Institute for Machine Learning and Artificial Intelligence, which is funded by the Federal Ministry of Research, Technology and Space (BMFTR) and the state of North Rhine-Westphalia.

\section*{AI Usage Disclosure.}
Generative AI tools were used for language editing and
software-engineering assistance under author supervision. All
experimental design decisions, analyses, numerical results, and claims
were verified by the authors against the code and result
records.

\bibliographystyle{IEEEtran}
\bibliography{references}

\end{document}